%% file: main.tex
\documentclass[10pt,twocolumn,letterpaper]{article}
\usepackage[pagenumbers]{cvpr}

\input{preamble}

\usepackage{alphalph}

\definecolor{cvprblue}{rgb}{0.21,0.49,0.74}
\usepackage[pagebackref,breaklinks,colorlinks,allcolors=cvprblue]{hyperref}
\hypersetup{pdftitle={SpaDAG: Planning and Learning with Checkable Task Graphs for Spatial Reasoning},pdfauthor={Yuxin Wang, Zhenxing Mi, Tianyuan Qu, Dan Xu}}

\title{SpaDAG: Planning and Learning with Checkable Task Graphs \\ for Spatial Reasoning}

\author{Yuxin Wang$^{1}$ \qquad Zhenxing Mi$^{1}$ \qquad Tianyuan Qu$^{2}$ \qquad Dan Xu$^{1}$\\
$^{1}$The Hong Kong University of Science and Technology \qquad $^{2}$The Chinese University of Hong Kong}

\begin{document}
\maketitle
\input{sec/0_abstract}

\input{sec/1_intro}

\input{sec/2_relatedworks}

\input{sec/3_method}

\input{sec/4_exp}

\input{sec/5_conclusion}
\input{sec/6_acknowledgments}
{
    \small

\input{refs_main}
}

\clearpage
\setcounter{figure}{0}
\setcounter{table}{0}
\renewcommand{\thefigure}{\AlphAlph{\value{figure}}}
\renewcommand{\thetable}{\AlphAlph{\value{table}}}
\renewcommand{\theHfigure}{supp.\thefigure}
\renewcommand{\theHtable}{supp.\thetable}
\renewcommand{\theHsection}{supp.\Alph{section}}
\renewcommand{\thepage}{\texorpdfstring{\arabic{page}}{S\arabic{page}}}
\input{sec/X_suppl}

{
    \small
    \renewcommand*{\backrefxxx}[3]{\hyperlink{page.S#1}{#1}}

\input{refs_supp}
}
\end{document}

%% file: preamble.tex
\usepackage{microtype}

\usepackage{pifont}
\usepackage{colortbl}
\newcommand{\cmark}{\ding{51}}
\newcommand{\xmark}{\ding{55}}
\newcommand{\xmarkg}{\textcolor{black!30}{\ding{55}}}

\usepackage{multirow}

%% file: sec/0_abstract.tex
\begin{abstract}
As vision-language models (VLMs) become increasingly capable of using tools, VLM-based agents can solve spatial reasoning problems by invoking 3D reconstruction systems, perception models, and other tools. 
Most existing agents, however, interleave planning and execution within one long chain of tool calls, leaving intermediate results undeclared and unchecked and allowing early errors to propagate to the answer.
We introduce SpaDAG, a structured planner–executor agent for spatial reasoning 
that first translates each question into a checkable task graph and then executes it node by node. 
In the task graph, nodes declare their inputs and output contracts, while edges encode the data flow between nodes. A free-form code agent then adapts its tool use to execute each node. 
At node boundaries, tool usage and outputs are checked, triggering revisions when needed. The structured plan makes each node’s output traceable and checkable, allowing problems that might remain hidden within a long trajectory to be exposed at the node level. 
Moreover, as a translator from questions to executable DAGs, the planner can be improved independently by learning from execution-verified plans, without requiring complex reward optimization over execution trajectories. 
Across five spatial reasoning benchmarks, SpaDAG achieves an average score of 72.3, compared with 65.2 for the strongest baseline, SpatialClaw~\cite{cho2026spatialclaw}, using the same backbone and tools. 
\par\noindent Project page: \href{https://w-ted.github.io/publications/SpaDAG/}{w-ted.github.io/publications/SpaDAG}
\end{abstract}

%% file: sec/1_intro.tex
\section{Introduction}
\label{sec:intro}

\begin{figure}[t]
  \centering
  \includegraphics[width=\linewidth]{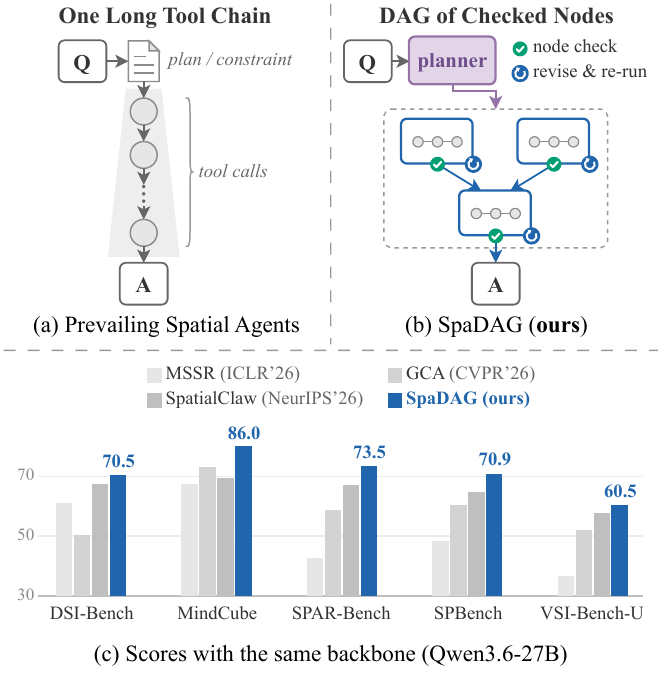}
  \caption{\textbf{Comparison of prevailing spatial agents with our SpaDAG.}
  \textbf{(a)}~Prevailing spatial agents execute a question in one long chain of tool calls with at most a global plan or constraint, leaving intermediate results undeclared and unchecked.
  \textbf{(b)}~SpaDAG writes a DAG whose nodes declare output contracts, and a free-form code agent executes each node.
  Tool use and outputs are checked at node boundaries without ground truth, and a node that fails a check is revised and re-run. 
  The compact plan also lets the planner be separately improved by learning from execution-verified plans.
  \textbf{(c)}~With the same backbone, SpaDAG outperforms all the prior agents on all five benchmarks.}
  \label{fig:teaser}
\end{figure}

Spatial reasoning aims to figure out where objects are and how they relate to one another in 3D space. 
This problem can be tackled with general-purpose vision-language models (VLMs)~\cite{openai2025gpt5,gemini2025gemini25,google2025gemini3,bai2025qwen3vl,wang2025internvl35} or with models specialized for spatial reasoning~\cite{ouyang2025spacer,wu2025spatialmllm,fan2026vlm3r,wu2025vilasr,li2026spatialladder,yang2026cambrians,yang2026vst,cai2026sensenova,li2026geothinker}. 
Instead of relying solely on single-pass chain-of-thought (CoT) reasoning over images and text, several agentic methods dedicated to spatial reasoning~\cite{marsili2025vadar,luo2026pySpatial,chen2026geometrically,guo2026pursuing,chen2026spacetools,zhang2026think3d,ruan2026allospatial,cho2026spatialclaw} solve these problems by calling tools, and they often improve further over pure CoT methods. For example, SpatialClaw writes code that calls 3D reconstruction and perception models, and with the same backbone, it clearly outperforms CoT on multi-view and video questions. 
Tool-augmented agents are a promising direction since they combine the coding and tool-calling abilities of frontier VLMs with the strong geometric priors of existing reconstruction and perception tools to better solve these problems.

Most such agents, however, interleave deciding and executing their intermediate steps within one long chain of tool calls (\cref{fig:teaser}a).
Even when a text plan or constraint precedes execution, it is written for the whole question and declares no checkable deliverable for any intermediate step. A requirement in a text plan can even be silently abandoned during execution without anyone noticing. 
As execution proceeds, each step carries the history before it, and intermediate quantities are scattered across the context. Interleaving decisions with execution in this way has two consequences.
First, errors that look like valid results are hard to detect. Whether the agent invokes an inappropriate tool or uses a tool incorrectly (\eg segmenting the wrong object), the result is not checked where it is produced and becomes a reference for subsequent steps. There is no declared deliverable to check it against, and no boundary right after that step at which it alone could be redone.
Second, the intermediate decisions of such agents are hard to improve. Improving these decisions requires optimizing the entire trajectory and apportioning credit for a single final answer among many tool calls. Reinforcement learning on agent trajectories, for example, must be split into stages~\cite{chen2026spacetools} or equipped with credit assignment for each tool call~\cite{feng2026taco}, making it  very costly.

To address both issues, we introduce SpaDAG, a structured planner–executor agent that plans and executes checkable graphs (\cref{fig:teaser}b). 
Given a question, the planner writes a task graph, a directed acyclic graph (DAG) of subtasks.
Each node is a subtask that declares its inputs and an output contract stating what it must deliver, and edges encode the data flow between nodes. Unlike a text plan or constraint written for the whole question, the DAG thus declares a deliverable for every intermediate step. 
A free-form code agent executes each node, and the result is checked at the node boundary without ground truth.
When a node returns, its result must match the type its contract declares, \eg a node that returns an option letter where a distance is claimed is unacceptable. 
After the whole graph has run, a dependence analysis traces which nodes the final answer depends on.
A checker on the same backbone, together with deterministic consistency checks, then reviews these nodes' tool use and output against their contracts. 
A node whose substantive error could change the answer is revised and re-run, and once it delivers a new value, every node downstream of it is re-run with that value.
These checks rest on the DAG, which, unlike a long chain, provides a contract to check each result against, a boundary at which only the faulty node is redone, and edges that show which later nodes must follow.

The DAG also addresses the second issue, since which intermediate results to compute and how to combine them are now written in the plan, a few hundred tokens long, rather than spread over an execution trace of hundreds of kilobytes. 
With the executor frozen, a plan can be re-executed and compared with other plans for the same question by outcome, so a systematic failure can be traced to how a question type is planned. 
We therefore improve the planner, a translator from questions to executable DAGs, by learning from execution-verified plans. Plans written with candidate planning patterns are executed by the frozen executor on held-out questions, and the planner is fine-tuned on plans that follow the patterns confirmed to be better. As the executor never changes, differences in outcome can be attributed to planning, and no reward optimization over long trajectories is needed.

Our contributions are as follows:
\begin{itemize}
  \item We propose SpaDAG, a planner--executor agent that plans each spatial question as a checkable task graph, in which every node is a subtask with declared deliverables executed by a free-form code agent.
  \item We make each node’s output checkable and revisable, exposing problems that are hard to detect in a long chain of tool calls at the node level. 
  \item We further independently improve the planner by learning from execution-verified plans, without costly reward optimization over long execution trajectories. 
\end{itemize}

%% file: sec/2_relatedworks.tex
\begin{figure*}[t]
  \centering
  \includegraphics[width=\linewidth]{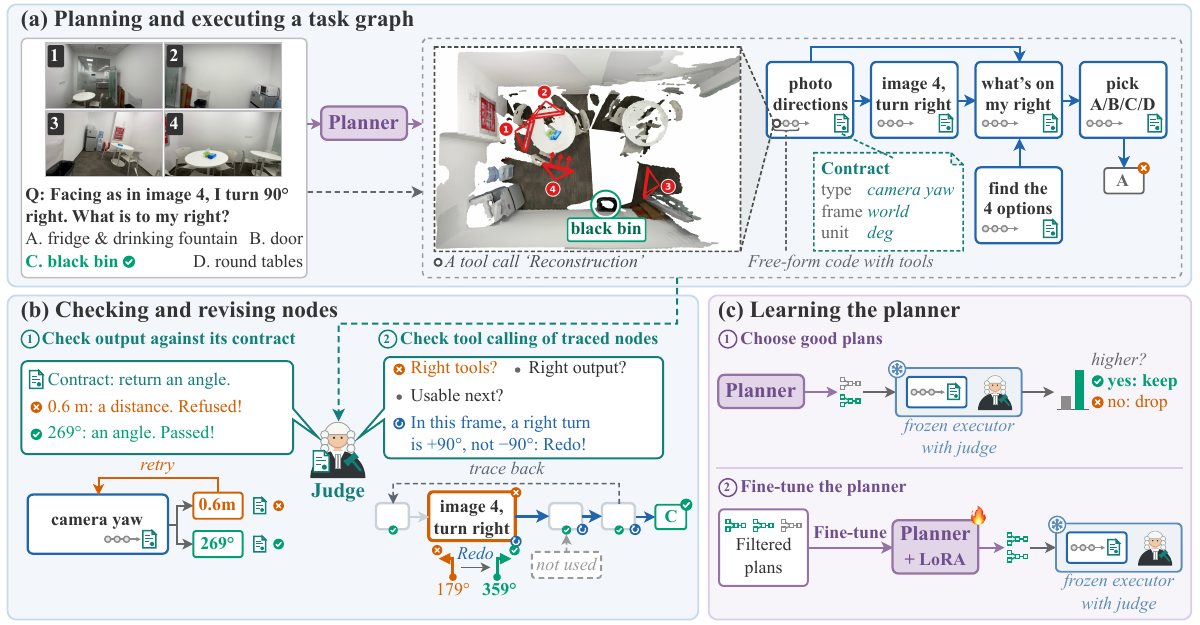}
  \caption{\textbf{Overview of our proposed agent system SpaDAG.}
  \textbf{(a)} The planner first reads the question and writes a task graph whose nodes declare output contracts (\eg, camera yaw, world frame, degrees). Each node is then run by a free-form code agent with tools.
  \textbf{(b)}~A judge that never sees the ground truth checks the nodes at two moments.
  When a node returns, its output is checked against its contract. After the graph has run, the judge traces the answer back to the nodes it depends on and reviews the tool use of traced nodes whether it used the right tools, delivered the right output, and is usable by the next node. 
  A faulty node is redone with the judge's feedback and, once the redo passes review, its downstream nodes are re-run.
  \textbf{(c)}~With the executor and its judge frozen, good planning patterns are kept if plans score higher on held-out questions. Only the planner is then fine-tuned with LoRA, and at test time it writes plans for the same frozen executor.
  }
  \label{fig:pipeline} 
\end{figure*}

\section{Related work}
\label{sec:relatedworks}

\par\noindent\textbf{Spatial reasoning with VLMs.}
Spatial reasoning benchmarks ask  the position and relation of objects, and how they move in 3D environments, given single images, multiple views, or videos~\cite{jia2026omnispatial,wang2026mindcube,yang2026mmsi,zhang2025spar,li2026spatialladder,yang2025thinking,brown2026benchmark,zhang2025dsibench}. 
General-purpose VLMs~\cite{openai2025gpt5,google2025gemini3,bai2025qwen3vl,wang2025internvl35} answer such questions by reasoning in language.
Models specialized for spatial reasoning are either trained on spatial data via supervised fine-tuning or reinforcement learning~\cite{chen2024spatialvlm,cheng2024spatialrgpt,ouyang2025spacer,li2026spatialladder,wang2025n3dvlm,yang2026cambrians,cai2026sensenova}, or equipped with 3D geometry modules~\cite{wu2025spatialmllm,fan2026vlm3r,hu2026g2vlm,cao2026spatialspeak}.
Both general-purpose and specialized models derive their answers from a single pass of reasoning over images and text, without reasoning over multiple rounds or explicitly drawing on powerful reconstruction or perception tools~\cite{wang2025vggt,lin2026da3,carion2026sam3}.

\par\noindent\textbf{Spatial reasoning with tool-augmented agents.}
Tool-augmented agents instead use reasoning and geometric tools to help answer spatial reasoning questions. Most such agents~\cite{cho2026spatialclaw,zhang2026think3d,chen2026spacetools,zhou2026spatialcli,li2026skill3d,ruan2026allospatial} interleave planning and execution within one long chain of tool calls, deciding what to do next at each step.
In such a chain, the agent may call an inappropriate tool or skip a necessary intermediate step~\cite{cho2026spatialclaw}, and no step declares a deliverable to check its result against. In contrast, SpaDAG first writes an explicit DAG plan in which each key step is defined as a checkable node.
A long chain also makes intermediate decisions hard to improve, since the credit for a single final answer must be distributed across many tool calls. SpaceTools~\cite{chen2026spacetools} notes that naive reinforcement learning (RL) over many tools faces a prohibitively large search space, so it first fine-tunes on traces from a frontier model and from a single-tool specialist trained with RL, and only then runs RL with the full toolset. TACO~\cite{feng2026taco} designs credit assignment for each tool call.
In contrast, SpaDAG's design of explicit DAG plan makes it possible to improve the planner independently, without complex reward optimization over execution trajectories.
Some agents also plan before execution. VADAR~\cite{marsili2025vadar} and pySpatial~\cite{luo2026pySpatial} write the whole solution as a program and run it once, so they cannot adapt to intermediate outputs. SpatialClaw~\cite{cho2026spatialclaw} starts its chain with a plain-text plan, and GCA~\cite{chen2026geometrically} first formalizes the question's reference frame and objective. Such plans and constraints are written for the whole question and declare no checkable deliverable for any intermediate step, so checking each step is left to the executing agent.

%% file: sec/3_method.tex
\section{Method}
\label{sec:method}

\subsection{Overview}
\label{sec:formulation}
Given a spatial reasoning question over a single image, multiple views, or a video, our goal is to predict an accurate answer by invoking 3D reconstruction and perception tools. Prevailing spatial agents execute a question as one long chain of tool calls (\cref{fig:teaser}a). Even when a global text plan or task constraint is generated beforehand, intermediate steps declare no explicit deliverables and lack clear boundaries for verification. Consequently, tool or geometric errors easily propagate to the final answer, and improving intermediate reasoning decisions remains tied to long trajectories.

To address this, SpaDAG adopts a planner--executor framework built around checkable task graphs (\cref{fig:teaser}b). Given a question, the planner constructs an explicit DAG as the plan, where edges encode data flow and each node defines a subtask with an explicit output contract. Each node is executed separately by a free-form code agent with tools (\cref{sec:planner_executor}), and its output is checked against its contract at the node boundary without ground truth, allowing faulty nodes to be revised and re-run (\cref{sec:checking}). Moreover, because this structured plan compactly captures high-level reasoning choices, we can freeze the execution and checking modules and directly optimize the planner on its own from execution-verified plans (\cref{sec:planner_opt}).

\subsection{Planning and Executing a Task Graph}
\label{sec:planner_executor}

\noindent\textbf{Task graph.}
A task graph $G = (V, E)$ decomposes a spatial question into a DAG of subtasks (\cref{fig:pipeline}a).
Each node in $V$ specifies a concise subtask description, its declared inputs (drawn from the visual input and/or parent nodes' outputs), and an output contract stating the target quantity type, coordinate reference frame, and unit (\eg, \textit{camera yaw} in the \textit{world} frame in degrees in \cref{fig:pipeline}a).
Directed edges in $E$ encode explicit data dependencies between subtasks, and a designated answer node delivers the final answer.
Crucially, $G$ contains no code. It fixes \emph{what} intermediate evidence each step must deliver, while leaving \emph{how} to obtain that evidence to node execution.

\smallskip\noindent\textbf{Planner.}
Acting as a question-to-DAG translator, the planner takes as input the original question and fixed planning guidelines specifying what geometric quantities the executor can measure with its tools, \eg, 3D reconstruction, object segmentation, and other tools.
After reasoning about the required spatial evidence, the planner emits $G$ in JSON format; if the output fails schema or acyclicity validation, it is re-prompted once with diagnostic messages.
In our experiments, we use Qwen3.6-27B~\cite{qwen2026qwen3627b} as the backbone.

\smallskip\noindent\textbf{Node execution.}
The executor runs nodes in topological order.
Each node is executed in an isolated session by a free-form multi-step code agent equipped with 3D reconstruction, text-prompted segmentation, geometric processing, and VLM query tools (\cref{fig:pipeline}a).
Conditioned on visual frames, the node's subtask description and output contract, and the concrete values delivered by its parent nodes, the code agent iteratively writes Python code, invokes tools, and inspects intermediate outputs until committing its deliverable.
Each node runs and receives only the final outputs of its parent nodes, thus trial-and-error tool calls within one node do not clutter downstream contexts. 
Across the whole graph, all nodes share a total budget of 100 steps per question, with each node limited to at most 20 steps.

\subsection{Checking and Revising on the Task Graph}
\label{sec:checking}

Explicit node contracts and boundaries allow a judge to check execution without ground truth (\cref{fig:pipeline}b). It checks each node's output against its contract when the node returns, and the tool use of traced nodes after the graph finishes.

\smallskip\noindent\textbf{Return-contract check.}
When a node returns, the judge deterministically checks whether the form of its output matches its declared contract, requiring three finite numbers for a 3D point or vector, a finite scalar for a distance or angle, and a non-empty string for the answer node.
If the output violates the contract, the judge refuses it and sends diagnostic feedback in the same session for up to two retries, ensuring that only valid intermediate values are passed to downstream nodes.
This check prevents nodes from bypassing geometric computation to guess the final answer early.
For example, on the left of \cref{fig:pipeline}b, the contract of $\mathrm{dist}(\textit{chair}, \textit{trash})$ requires a distance; when the node instead returns the option letter ``A'', the judge refuses the output and prompts the node to recompute until it returns a valid distance of 0.64\,m. 

\noindent\textbf{Tool-use review.}
Even when an output has a valid format, its geometric calculation can still be wrong.
After the graph produces an initial answer, a text-only VLM judge built on the same backbone works with deterministic consistency checks to review the execution, as shown on the right of \cref{fig:pipeline}b.
First, the judge performs a dependence trace-back from the answer node along the DAG and code data flow to identify which nodes actually affect the initial answer, skipping unused branches.
Each traced node is then reviewed in a fresh session given its contract, downstream usage, and condensed executed code and outputs. 
Specifically, the judge answers three questions.

\emph{Right tools?} Did the node use appropriate tools on the right frames and objects, in valid coordinate frames?

\emph{Right output?} Does the returned value actually come from the preceding tool results rather than contradict them?

\emph{Usable next?} Can downstream nodes use this output?

\noindent\textbf{Targeted node revision.}
A node is sent back for revision when the review finds an error in its own execution that affects its computed conclusion and could alter the initial answer.
The node's code agent then redoes the subtask with the judge's findings and suggested fix appended.
The revised output is adopted only if it passes a second review with no such errors remaining.
Whenever an adopted revision changes the node's output, all downstream nodes in the DAG are automatically re-run with the updated value to produce the revised answer, while upstream and unrelated nodes remain untouched.
Unlike a free-form chain, this revision loop can rely on an explicit contract to check against, a node boundary where one faulty subtask can be redone in isolation, and DAG edges that specify which downstream steps must be updated.
In \cref{tab:revision}, we analyze how often these node-level checks trigger re-runs and flip answers toward the right solution across all five benchmarks.

\subsection{Learning the Planner}
\label{sec:planner_opt}

\noindent\textbf{Checkable task graphs as a learning target.}
Directly optimizing an agent over multi-turn tool trajectories requires costly reinforcement learning and credit assignment across many code steps. 
In SpaDAG, high-level reasoning decisions are concentrated in a compact task graph $G$ of only a few hundred tokens, so we can freeze the executor and judge and train only the planner, as shown in \cref{fig:pipeline}c.
Crucially, unlike a free-form text outline that an agent can ignore or override mid-chain, $G$ directly governs execution. Each node enforces an explicit output contract and undergoes node-level verification.
Changes in $G$ therefore translate directly into the subtasks executed and checked, and averaging task scores from the frozen executor and judge across questions provides a reliable signal for comparing planning strategies.

\noindent\textbf{Choosing good plans via execution verification.}
A straightforward way to search for better plans would be to sample multiple graphs from the base planner under its default prompt and keep the highest-scoring one on each question.
However, repeated sampling from a single prompt produces largely similar graph structures and seldom discovers new task decompositions or geometric conventions on its own.
In addition, executing a plan once on a single question carries randomness from code generation and tool readings, so ranking plans per question often selects execution luck rather than better planning.
To explore richer graph structures, we construct a diverse pool of candidate planning prompts that emphasize different task decompositions and tool-use strategies, such as resolving single-view quantities before cross-view alignment.
As shown at the top of \cref{fig:pipeline}c, each candidate prompt $h$ defines a planning pattern, which we evaluate across a held-out set $D$ of relevant questions disjoint from all test benchmarks.
For every question $x \in D$, the base planner generates a baseline graph $G(x)$ under its standard guidelines and a candidate graph $G_h(x)$ with prompt $h$ appended.
The frozen executor and judge execute both graphs to measure the average score gain
\begin{equation}
  \Delta(h) = \frac{1}{|D|} \sum_{x \in D} \Big[ s\big(x, G_h(x)\big) - s\big(x, G(x)\big) \Big],
  \label{eq:gain}
\end{equation}
where $s(x, G)$ denotes the task score of executing graph $G$ on held-out question $x$.
Averaging over $D$ cancels out single-question execution noise and isolates whether the planning pattern induced by $h$ consistently improves execution.
A candidate prompt is kept when $\Delta(h)$ exceeds a threshold. 

\noindent\textbf{Fine-tuning the planner.}
Using the kept prompts, we generate plans on held-out questions disjoint from all test benchmarks, and clean the reasoning trace so that it does not quote the extra prompt instructions. 
We also include replay plans produced by the base planner so that general planning ability is preserved across all task types, yielding about 18.9k training examples in total.
As shown in \cref{fig:pipeline}c, we remove all extra prompt instructions $h$ from the training inputs so that each input contains only the raw question and standard guidelines, paired with the verified JSON task graph as the target output. 
With the executor and judge frozen, we attach LoRA~\cite{hu2022lora} adapters of rank 32 and $\alpha=64$ to all linear layers of the planner backbone and perform supervised fine-tuning in BF16 for one epoch. 
At test time, the fine-tuned planner maps each question to a checkable task graph for the same frozen executor and judge, improving planning without reward optimization over execution trajectories.
\cref{tab:training} compares different training strategies for the planner.

%% file: sec/4_exp.tex
\begin{table}[t]
  \centering
  \caption{\textbf{Ablation study of SpaDAG components} under the same backbone, tools, and step budget.
  While an unchecked task graph scores below SpatialClaw, its explicit node contracts and boundaries enable node-level checking (+4.9) and planner learning (+9.3), reaching \textbf{72.3} overall.}
  \label{tab:modules}
  \small
  \setlength{\tabcolsep}{2.8pt}
  \begin{tabular}{@{}lccccc@{}}
    \toprule
    Method & DAG & Check & \begin{tabular}[c]{@{}c@{}}Learned\\[-2pt]Planner\end{tabular} & Avg. & $\Delta$ \\
    \midrule
    SpatialClaw (100 steps)  & \xmarkg & \xmarkg & \xmarkg & 65.2 & -- \\
    \midrule
    Task graph only          & \cmark  & \xmarkg & \xmarkg & 63.0 & -- \\
    SpaDAG (base planner)          & \cmark  & \cmark  & \xmarkg & 67.9 & +4.9 \\
    \rowcolor{cvprblue!12}
    \textbf{SpaDAG (learned planner)} & \cmark  & \cmark  & \cmark  & \textbf{72.3} & +9.3 \\
    \specialrule{\heavyrulewidth}{0pt}{\belowbottomsep}
  \end{tabular}
\end{table}

\section{Experiments}
\label{sec:experiments}

\subsection{Setup}
\label{sec:exp_setup}

\noindent\textbf{Benchmarks and metrics.}
We evaluate on five spatial reasoning benchmarks, namely SPBench~\cite{li2026spatialladder}, MindCube~\cite{wang2026mindcube}, SPAR-Bench~\cite{zhang2025spar}, DSI-Bench~\cite{zhang2025dsibench}, and VSI-Bench-U~\cite{yang2025thinking,brown2026benchmark}.
Following SpatialClaw~\cite{cho2026spatialclaw}, we test on 1,000 questions per benchmark, and score each with its official metric and subtask weighting, where multiple-choice answers receive 1 or 0 and numerical answers receive partial credit under mean relative accuracy (MRA)~\cite{yang2025thinking}. We report the unweighted mean across all five benchmarks. 
We report two variants of SpaDAG that share the same executor and judge and differ only in the planner. \textbf{SpaDAG (base planner)} uses the backbone itself as the planner, and \textbf{SpaDAG (learned planner)} uses the fine-tuned planner.

\smallskip\noindent\textbf{Implementation and baselines.}
Unless otherwise specified, SpaDAG uses Qwen3.6-27B~\cite{qwen2026qwen3627b} for the planner, node executor, and judge, and shares the same 3D reconstruction and perception tools and per-question step budget as SpatialClaw~\cite{cho2026spatialclaw}.
In \cref{tab:main}, we compare SpaDAG against \emph{general-purpose VLMs}~\cite{wang2025internvl35,gemma2026gemma4,bai2025qwen3vl,qwen2026qwen35,qwen2026qwen3627b,qwen2026qwen36a3b,qwen2026qwen38} with CoT reasoning and no external tools, \emph{spatial-specialized VLMs}~\cite{ouyang2025spacer,fan2026vlm3r,zheng2025vgllm,liu2026spatialssrl,wu2025spatialmllm,zhang2026spatialstack,cai2026sensenova} under their official CoT or direct-answering settings, and \emph{tool-augmented agents} including VADAR~\cite{marsili2025vadar}, pySpatial~\cite{luo2026pySpatial}, SpaceTools~\cite{chen2026spacetools}, MSSR~\cite{guo2026pursuing}, GCA~\cite{chen2026geometrically}, and SpatialClaw~\cite{cho2026spatialclaw}.
All agent baselines run with Qwen3.6-27B.
We evaluate all baselines on the same benchmark questions.
To account for randomness, both variants of SpaDAG are averaged over three separately generated plan sets, each executed once.

\subsection{Main results}
\label{sec:exp_main}

\begin{table*}[t]
  \centering
  \caption{\textbf{Results on five spatial reasoning benchmarks.}
  Among VLMs and tool-augmented agents that use Qwen3.6-27B, SpaDAG achieves the best average score on five benchmarks. Even with the base planner, it outperforms SpatialClaw, the strongest baseline with the same backbone and tools, on every benchmark. 
  $^\dagger$VADAR~\cite{marsili2025vadar} is evaluated only on the single-image questions it supports.
  }
  \label{tab:main}
  \small
  \setlength{\tabcolsep}{4pt}
  \begin{tabular*}{\textwidth}{@{\extracolsep{\fill}}lcccccccc@{}}
    \toprule
    \multirow{2}{*}[-0.5ex]{Method} & \multicolumn{2}{c}{Paradigm} & \multicolumn{3}{c}{Single-image / multi-image} & \multicolumn{2}{c}{Video} & \multirow{2}{*}[-0.5ex]{Avg.} \\
    \cmidrule(lr){2-3} \cmidrule(lr){4-6} \cmidrule(lr){7-8}
    & Plan & Execution & SPBench & MindCube & SPAR-Bench & DSI-Bench & VSI-Bench-U & \\
    \midrule
    \multicolumn{9}{@{}l}{\textit{General VLMs (no tools)}} \\
    InternVL3.5-8B~\cite{wang2025internvl35}        & \multicolumn{2}{c}{CoT} & 53.3 & 38.8 & 43.5 & 37.3 & 45.6 & 43.7 \\
    Gemma4-31B~\cite{gemma2026gemma4}               & \multicolumn{2}{c}{CoT} & 54.5 & 61.1 & 54.4 & 46.0 & 49.6 & 53.1 \\
    Qwen3-VL-8B-Thinking~\cite{bai2025qwen3vl}      & \multicolumn{2}{c}{CoT} & 52.6 & 37.0 & 47.6 & 37.3 & 44.9 & 43.9 \\
    Qwen3.5-122B-A10B~\cite{qwen2026qwen35}         & \multicolumn{2}{c}{CoT} & 52.4 & 47.5 & 55.7 & 46.9 & 56.3 & 51.8 \\
    Qwen3.6-27B~\cite{qwen2026qwen3627b}            & \multicolumn{2}{c}{CoT} & 56.1 & 50.6 & 55.5 & 47.9 & 55.5 & 53.1 \\
    Qwen3.6-35B-A3B~\cite{qwen2026qwen36a3b}        & \multicolumn{2}{c}{CoT} & 51.6 & 47.0 & 53.1 & 48.0 & 53.7 & 50.7 \\
    Qwen3.8-27B~\cite{qwen2026qwen38,qwen2026qwen3827b} & \multicolumn{2}{c}{CoT} & 57.7 & 70.8 & 62.1 & 61.5 & \textbf{60.8} & 62.6 \\
    \midrule
    \multicolumn{9}{@{}l}{\textit{Spatial-specialized VLMs (no tools)}} \\
    SpaceR-7B~\cite{ouyang2025spacer}               & \multicolumn{2}{c}{CoT}    & 57.2 & 23.4 & 39.2 & 39.7 & 35.3 & 38.9 \\
    VLM-3R-7B~\cite{fan2026vlm3r}                   & \multicolumn{2}{c}{Direct} & 63.0 & 34.4 & 43.2 & 35.6 & 56.0 & 46.4 \\
    VG-LLM-8B~\cite{zheng2025vgllm}                 & \multicolumn{2}{c}{Direct} & 59.9 & 26.2 & 72.9 & 42.2 & 46.1 & 49.5 \\
    Spatial-SSRL-7B~\cite{liu2026spatialssrl}       & \multicolumn{2}{c}{CoT}    & 48.1 & 23.6 & 38.0 & 39.5 & 30.4 & 35.9 \\
    Spatial-MLLM-v1.1-3B~\cite{wu2025spatialmllm}   & \multicolumn{2}{c}{Direct} & 60.0 & 58.9 & 32.2 & 37.8 & 49.4 & 47.6 \\
    SpatialStack-5B~\cite{zhang2026spatialstack}    & \multicolumn{2}{c}{Direct} & 66.2 & 39.2 & \underline{73.1} & 39.1 & 58.2 & 55.2 \\
    SenseNova-SI-1.3-8B~\cite{cai2026sensenova}     & \multicolumn{2}{c}{Direct} & \underline{67.3} & 67.7 & 48.4 & 41.1 & 57.2 & 56.4 \\
    \midrule
    \multicolumn{9}{@{}l}{\textit{Tool-augmented agents (Qwen3.6-27B)}} \\
    VADAR~\cite{marsili2025vadar}$^\dagger$                & \multicolumn{2}{c}{Program} & 28.5 & -- & 29.8 & -- & -- & -- \\
    pySpatial~\cite{luo2026pySpatial}                & \multicolumn{2}{c}{Program} & 40.4 & 55.8 & 47.9 & 44.5 & 37.4 & 45.2 \\
    SpaceTools~\cite{chen2026spacetools}             & --         & Tool call & 53.9 & 41.2 & 51.1 & 45.9 & 49.9 & 48.4 \\
    MSSR~\cite{guo2026pursuing}                      & --         & Code & 48.4 & 67.4 & 42.8 & 61.0 & 36.7 & 51.3 \\
    GCA~\cite{chen2026geometrically}                 & Goal       & Tool call & 60.4 & \underline{73.1} & 58.6 & 50.3 & 51.9 & 58.9 \\
    SpatialClaw~\cite{cho2026spatialclaw} (100 steps) & Text       & Code & 64.7 & 69.3 & 67.1 & 67.4 & 57.6 & 65.2 \\
    \textbf{SpaDAG (base planner)} & DAG & Code & 67.0 & 71.6 & 72.5 & \underline{68.9} & 59.3 & \underline{67.9} \\
    \textbf{SpaDAG (learned planner)} & DAG & Code & \textbf{70.9} & \textbf{86.0} & \textbf{73.5} & \textbf{70.5} & \underline{60.5} & \textbf{72.3} \\
    \bottomrule
  \end{tabular*}
\end{table*}

\begin{table}[t]
  \centering
  \caption{\textbf{Effect of node-level checking across benchmarks.}
  Comparing the unchecked task graph with SpaDAG with the base planner (\textit{+~Check}) on the same plans, checking triggers node re-runs in 41.8\% of runs and flips far more answers to better than worse, yielding a \textbf{+4.9} average score gain.
  }
  \label{tab:revision}
  \footnotesize
  \setlength{\tabcolsep}{1.2pt}
  \begin{tabular*}{\linewidth}{@{\extracolsep{\fill}}lcccccc@{}}
    \toprule
    \multirow{2}{*}[-0.5ex]{Benchmark} & Node & \multicolumn{2}{c}{Better $\uparrow$ / worse $\downarrow$ (\%)} & \multicolumn{3}{c}{Score} \\
    \cmidrule(lr){3-4} \cmidrule(lr){5-7}
    & re-run & +\,Check & Repeated & No-check & +\,Check & $\Delta$ \\
    \midrule
    SPBench     & 28.2\% & 23.9\,/\,17.0 & 20.0\,/\,18.7 & 62.7 & 67.0 & +4.2 \\
    MindCube    & 30.7\% & 8.1\,/\,6.7   & 8.5\,/\,8.2   & 70.2 & 71.6 & +1.5 \\
    SPAR-Bench  & 60.2\% & 23.3\,/\,13.5 & 14.7\,/\,16.1 & 65.0 & 72.5 & +7.5 \\
    DSI-Bench   & 35.7\% & 11.4\,/\,6.8  & 9.6\,/\,10.2  & 64.4 & 68.9 & +4.6 \\
    VSI-Bench-U & 54.0\% & 29.4\,/\,21.7 & 26.0\,/\,25.2 & 52.6 & 59.3 & +6.7 \\
    \midrule
    Avg.                                & 41.8\% & 19.2\,/\,13.1   & 15.8\,/\,15.7 & 63.0 & \textbf{67.9} & \textbf{+4.9} \\
    Net flips ($\uparrow\!-\!\downarrow$) & --     & \textbf{+6.1\%} & +0.1\%        & --   & --   & --   \\
    Better-flip ratio                   & --     & \textbf{59.4\%} & 50.2\%        & --   & --   & --   \\
    \bottomrule
  \end{tabular*}
\end{table}

\noindent\textbf{Quantitative results.}
\Cref{tab:main} reports the results across all five spatial reasoning benchmarks.
Among Qwen3.6-27B agents, SpaDAG achieves the best score on every benchmark.
Fixed-program methods such as pySpatial at 45.2 cannot adapt to intermediate outputs, while multi-step agents including GCA at 58.9 and SpatialClaw at 65.2 remain limited by unverified trajectories.
SpaDAG is also more balanced than spatial-specialized VLMs.
Comparing both variants of SpaDAG with SpatialClaw under the same model, tools, and step budget isolates both parts of our design.
With the base planner, 
checkable task graphs
raise the average from 65.2 to 67.9.
Replacing only the planner with the learned one, with the executor and judge frozen, improves every benchmark further to a 72.3 average.
Together, these consistent gains confirm that checkable execution and decoupled planner learning both work effectively.

\begin{figure*}[t]
  \centering
  \includegraphics[width=\linewidth]{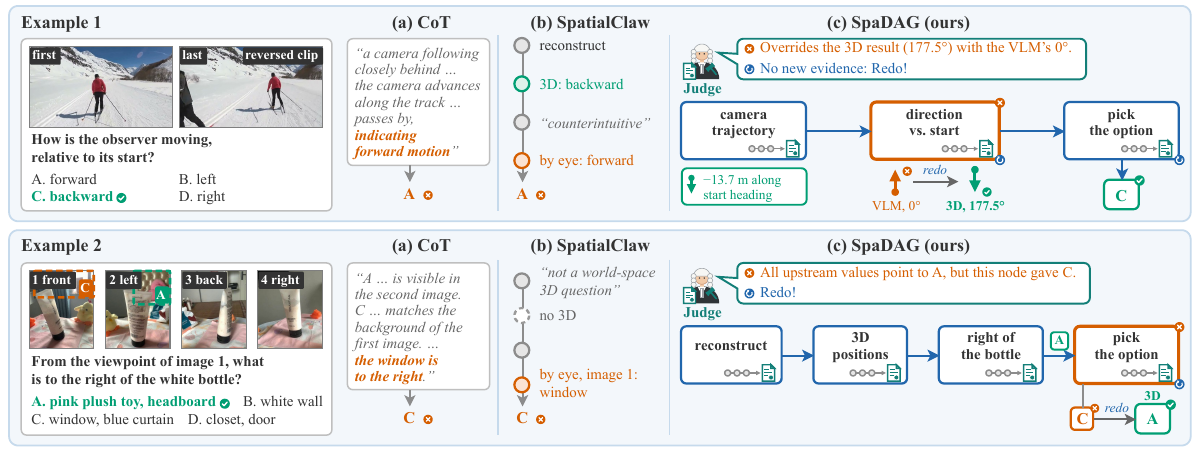}
  \caption{\textbf{Qualitative comparison of CoT, SpatialClaw, and SpaDAG with the same backbone.}
SpaDAG catches and revises execution errors at the node level, where CoT and SpatialClaw fail.
On both video (Example~1) and multi-image (Example~2) questions, this node-level revision corrects the agent when it overrides a valid intermediate 3D result or chooses a wrong answer despite upstream evidence.}
  \label{fig:revision}
\end{figure*}

\begin{figure*}[t]
  \centering
  \includegraphics[width=\linewidth]{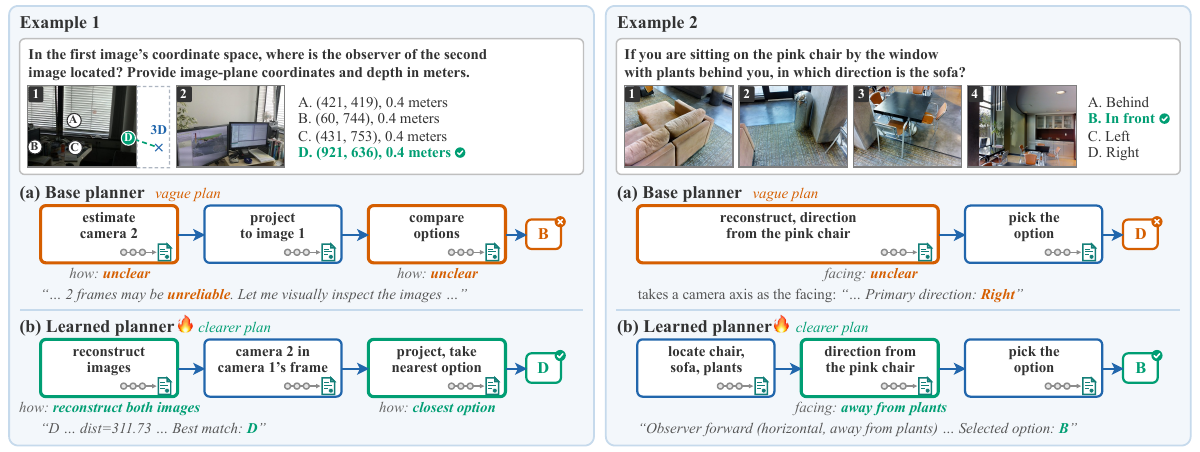}
  \caption{\textbf{Qualitative comparison of the base planner and our learned planner.}
  With the same executor and tools, our fine-tuned planner translates questions into clearer plans, spelling out what the base planner leaves vague, such as how to estimate camera~2 and compare options (Example~1) and which way the observer faces (Example~2).
The executor thus no longer falls back to visual inspection or takes a camera axis as the facing, making execution less error-prone.
  }
  \label{fig:plans}
\end{figure*}

\smallskip\noindent\textbf{Qualitative results.}
\Cref{fig:revision} and \cref{fig:plans} illustrate the respective advantages of the two sources of gain, node-level checking and planner learning.
In \cref{fig:revision}, SpaDAG with the base planner uses the node-level judge to catch and revise execution errors.
Whereas CoT and SpatialClaw rely on visual appearance, SpaDAG detects when a node overrides a valid 3D measurement in Example~1 or contradicts upstream evidence in Example~2, triggering a targeted redo to recover the right answer.
In \cref{fig:plans}, the learned planner writes clearer task graphs.
Where the base planner leaves key details vague, our learned planner states them explicitly.

\subsection{Ablation Study}
\label{sec:exp_ablation_modules}

\noindent\textbf{Component contributions.}
\Cref{tab:modules} isolates the effect of each module in \cref{fig:pipeline}.
Without active verification, executing the task graph scores 63.0, below SpatialClaw at 65.2.
Crucially, the task graph establishes per-node contracts and boundaries that a free-form chain lacks, enabling node-level checking and revision to raise the average score by +4.9 points to 67.9 with the base planner. 
Freezing the executor and fine-tuning only the planner adds another +4.4 points to reach 72.3 (+7.1 over SpatialClaw), showing that both modules contribute to the final gain.

\smallskip\noindent\textbf{Effect of checkable task graphs.}
\Cref{tab:revision} analyzes node-level checking across 15,000 paired runs on the same plans.
Checking triggers node re-runs in 41.8\% of runs on average,
and flips more answers to better than worse on every benchmark.
While 13.1\% of answers flip worse, independent repeated runs without checking already exhibit symmetric 15.8\% / 15.7\% random flips, whereas checking drives a clear +6.1\% net-positive shift with a 59.4\% better-flip ratio.

\begin{table}[t]
  \centering
  \caption{\textbf{Ablation study of planner training strategies.}
  With the same trainable parameter budget, we compare DPO, SFT, and SFT + DPO on execution-verified plans.
  Our strategy outperforms all alternative training methods.}
  \label{tab:training}
  \small
  \setlength{\tabcolsep}{4pt}
  \begin{tabular}{@{}lclc@{}}
    \toprule
    Planner & \shortstack{Param.} & \shortstack{Training data} & Avg. \\
    \midrule
    Base planner (no training)    & 0    & 0                   & 68.20 \\
    DPO                      & 233M & 2.8K pairs            & 67.82 \\
    SFT warm-up                   & 233M & 1.6K              & 70.07 \\
    SFT warm-up + DPO             & 233M & 1.6K + 2.8K pairs & 65.29 \\
    \midrule
    SFT (ours)  & 233M & 18.9K              & \textbf{73.21} \\
    \bottomrule
  \end{tabular}
\end{table}

\smallskip\noindent\textbf{Ablation of planner training strategies.}\label{sec:exp_planner}
With the executor and judge frozen, we compare different planner training strategies under the same 233M LoRA parameter budget on a 2,000-question subset across the five benchmarks.
Direct DPO on 2.8K preference pairs fails to improve over the base planner.
Warming up with 1.6K SFT examples raises the average score to 70.07, but subsequent DPO drops it back to 65.29.
In contrast, our SFT on 18.9K execution-verified plans achieves the highest score of 73.21, showing that directly supervising the planner on verified task graphs outperforms preference-based alternatives.

\subsection{Generalization}
\label{sec:exp_backbone}

\begin{table}[t]
  \centering
  \caption{\textbf{Generalization to a stronger backbone and unseen benchmarks.}
  \textbf{Top:} replacing the backbone with the stronger Qwen3.8-27B shows that SpaDAG with the base planner already outperforms SpatialClaw, and the learned planner brings further gains.
  \textbf{Bottom:} our Qwen3.6-27B SpaDAG from \cref{tab:main} generalizes directly to ViewSpatial-Bench and MMSI-Bench, two unseen benchmarks during planner learning.}
  \label{tab:backbone}
  \small
  \setlength{\tabcolsep}{4pt}
  \begin{tabular}{@{}lccc@{}}
    \toprule
    \multirow{2}{*}[-0.5ex]{Benchmark} & \multirow{2}{*}[-0.5ex]{SpatialClaw} & \multicolumn{2}{c}{SpaDAG} \\
    \cmidrule(lr){3-4}
    & & \shortstack{Base\\planner} & \shortstack{Learned\\planner} \\
    \midrule
    \multicolumn{4}{@{}l}{\textit{Stronger backbone: Qwen3.8-27B}} \\
    SPBench     & 69.0 & 70.0 & \textbf{76.0} \\
    MindCube    & 81.8 & 84.0 & \textbf{94.0} \\
    SPAR-Bench  & 68.5 & 72.7 & \textbf{72.9} \\
    DSI-Bench   & 75.7 & 75.8 & \textbf{78.0} \\
    VSI-Bench-U & 60.7 & 61.3 & \textbf{66.1} \\
    Avg.        & 71.1 & 72.7 & \textbf{77.4} \\
    \midrule
    \multicolumn{4}{@{}l}{\textit{Unseen benchmarks: Qwen3.6-27B}} \\
    ViewSpatial-Bench~\cite{li2026viewspatial} & 58.4 & 61.6 & \textbf{62.2} \\
    MMSI-Bench~\cite{yang2026mmsi}             & 52.2 & 54.6 & \textbf{55.0} \\
    Avg.              & 55.3 & 58.1 & \textbf{58.6} \\
    \bottomrule
  \end{tabular}
\end{table}

\Cref{tab:backbone} tests generalization to a stronger backbone and to unseen benchmarks, with one run per setting.

\smallskip\noindent\textbf{Generalization to a stronger backbone.}
In the top block of \cref{tab:backbone}, we replace Qwen3.6-27B with the stronger Qwen3.8-27B~\cite{qwen2026qwen38,qwen2026qwen3827b} across every agent role on all five benchmarks in \cref{tab:main}. 
To obtain the learned planner, we keep the Qwen3.8-27B executor and judge frozen and fine-tune only the planner with LoRA on the same set of execution-verified plans.
Even on this stronger model, SpaDAG with the base planner raises the average score from 71.1 for SpatialClaw to 72.7, and the learned planner improves it further to 77.4.
This confirms that both checkable task graphs and planner learning remain effective on a stronger backbone.

\smallskip\noindent\textbf{Generalization to unseen benchmarks.}
In the bottom block of \cref{tab:backbone}, we directly evaluate our SpaDAG from \cref{tab:main} without any prompt changes or retraining on two benchmarks unseen during planner learning, ViewSpatial-Bench~\cite{li2026viewspatial} and MMSI-Bench~\cite{yang2026mmsi}, with 1,000 questions each.
With the base planner, SpaDAG improves over SpatialClaw from 58.4 to 61.6 on ViewSpatial-Bench and from 52.2 to 54.6 on MMSI-Bench, lifting the average from 55.3 to 58.1.
The learned planner advances the scores further to 62.2 and 55.0, showing that our SpaDAG generalizes well to spatial benchmarks that the planner has never seen.

\subsection{Execution cost and stability}
\label{sec:exp_cost}

\begin{figure}[t]
  \centering
  \includegraphics[width=\linewidth]{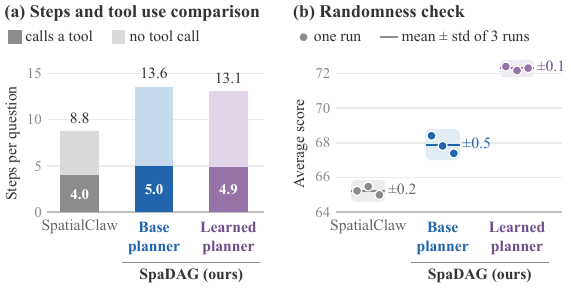}
  \caption{\textbf{Execution cost and score stability.}
  \textbf{Left:} Average steps per question. Compared with SpatialClaw, SpaDAG uses more steps per question, in exchange for higher score.
  \textbf{Right:} Average score over the five benchmarks across three runs per method. Although individual answers can flip across runs as seen in \cref{tab:revision}, the overall mean score stays stable.}
  \label{fig:steps_variance}
\end{figure}

On the left of \cref{fig:steps_variance}, multi-node execution and node re-runs increase the average steps per question from 8.8 for SpatialClaw to 13.6 and 13.1 with the base and learned planners, while tool-calling steps rise only slightly from 4.0 to 5.0 and 4.9 in exchange for higher accuracy.
On the right, although individual answers can flip better or worse across runs due to execution randomness as shown in \cref{tab:revision}, these symmetric flips cancel out over all 5,000 questions and leave stable mean scores of $65.2 \pm 0.2$, $67.9 \pm 0.5$, and $72.3 \pm 0.1$ for SpatialClaw and SpaDAG with the base and learned planners, respectively.
This variation is far smaller
than the gains between methods, and averaging over three runs rules out randomness behind our improvements.

%% file: sec/5_conclusion.tex
\section{Conclusion}
\label{sec:conclusion}
We presented SpaDAG, a structured planner--executor agent for spatial reasoning built on checkable task graphs.
Rather than interleaving planning and execution within one long chain of tool calls, SpaDAG translates each question into a task graph whose nodes declare output contracts and are executed by a free-form code agent.
These contracts and node boundaries allow tool use and intermediate outputs to be checked without ground truth, revising and re-running faulty nodes before errors propagate downstream.
Moreover, 
we can freeze the executor and judge and fine-tune the planner independently on execution-verified plans, avoiding costly reward optimization over long trajectories.
Across five spatial reasoning benchmarks, SpaDAG 
outperforms the strongest baseline under the same backbone and tools.

\par\noindent\textbf{Limitations.}
First, accuracy on fine-grained metric questions such as object size and distance remains bounded by errors in the underlying 3D reconstruction and segmentation tools.
Second, verifying candidate planning patterns requires graph executions, and node-level checking adds extra model calls at test time.
Finally, our experiments focus on 27B-scale Qwen backbones, and extending SpaDAG to broader model families is left for future work.

%% file: sec/6_acknowledgments.tex
\section*{Acknowledgments}
Apart from the VLMs used in our experiments (\cref{sec:experiments}), we used Cursor to edit the manuscript, assist with drawing figures, write parts of the code, and help with debugging.
The authors reviewed all AI-assisted content and take full responsibility for this paper.

%% file: sec/X_suppl.tex
\clearpage
\setcounter{page}{1}
\maketitlesupplementary
\appendix

\noindent In this supplementary material, \Cref{sec:supp_exp} presents additional ablations and diagnostic analyses of SpaDAG. \Cref{sec:supp_impl} provides
implementation details on the task-graph format and baseline reproductions.\par\medskip

\noindent\textbf{Contents}\par\smallskip
{\small\noindent
\begin{tabular*}{\columnwidth}{@{}l@{\hspace{0.6em}}l@{\extracolsep{\fill}}r@{}}
\ref{sec:supp_exp} & Additional experiments & \pageref{sec:supp_exp} \\
 & \ref{sec:supp_components}\enspace Contribution of each component & \pageref{sec:supp_components} \\
 & \ref{sec:supp_blind}\enspace Plan analysis via no-image answering & \pageref{sec:supp_blind} \\
 & \ref{sec:supp_traj}\enspace Execution trajectories & \pageref{sec:supp_traj} \\
 & \ref{sec:supp_failure}\enspace Sources of the remaining errors & \pageref{sec:supp_failure} \\
\ref{sec:supp_impl} & Implementation details & \pageref{sec:supp_impl} \\
 & \ref{sec:supp_plan}\enspace Plan format & \pageref{sec:supp_plan} \\
 & \ref{sec:supp_baselines}\enspace Baseline reproduction and adaptation & \pageref{sec:supp_baselines} \\
\end{tabular*}\par}

\section{Additional experiments}
\label{sec:supp_exp}

\subsection{Contribution of each component}
\label{sec:supp_components}

In \cref{tab:modules}, node-level checking and planner learning are added sequentially, leaving open whether the learned
planner still helps without test-time checking. \Cref{tab:supp_components} completes this $2 \times 2$ ablation across
all five benchmarks under the same backbone, tools, and step budget by adding \textit{Task graph + learned planner},
which executes the learned plans with the unchecked executor of \textit{Task graph only}.

Both components improve accuracy on every benchmark with or without the other. Planner learning raises the average score
from 63.0 to 69.2 without checking and from 67.9 to 72.3 with checking, while node-level checking adds 4.9 points on the
base plans and 3.1 points on the learned plans. Their gains are slightly less than additive because clearer learned
plans already avoid part of the execution mistakes that checking would otherwise catch. Across benchmarks, planner
learning brings its largest gains on the image benchmarks, whereas checking remains crucial on the video benchmarks,
adding 3.3 points on DSI-Bench and 5.2 points on VSI-Bench-U even with the learned planner.
Overall, planner learning and
node-level checking work independently yet complementarily, and combining them reaches 72.3 on average and performs best
on every benchmark.

\begin{table*}[t]
  \centering
\caption{\textbf{Contribution of each component across the five benchmarks.} Under the same backbone, tools, and
step budget on the 5{,}000 questions of \cref{tab:main}, \textit{Task graph + learned planner} completes
\cref{tab:modules} by running the learned plans without checking. Node-level checking and planner learning each
improve accuracy with or without the other, and combining them performs best on every benchmark. Gains are computed
from unrounded scores.}
  \label{tab:supp_components}
  \small
  \setlength{\tabcolsep}{4pt}
  \begin{tabular*}{\textwidth}{@{\extracolsep{\fill}}lccccccccc@{}}
    \toprule
    Method & DAG & Check & \begin{tabular}[c]{@{}c@{}}Learned\\[-2pt]Planner\end{tabular} & SPBench & MindCube & SPAR-Bench & DSI-Bench & VSI-Bench-U & Avg. \\
    \midrule
    SpatialClaw~\cite{S-cho2026spatialclaw} (100 steps) & \xmarkg & \xmarkg & \xmarkg & 64.7 & 69.3 & 67.1 & 67.4 & 57.6 & 65.2 \\
    \midrule
    Task graph only                      & \cmark & \xmarkg & \xmarkg & 62.7 & 70.2 & 65.0 & 64.4 & 52.6 & 63.0 \\
    SpaDAG (base planner)                & \cmark & \cmark & \xmarkg & 67.0 & 71.6 & 72.5 & 68.9 & 59.3 & 67.9 \\
    Task graph + learned planner         & \cmark & \xmarkg & \cmark & 69.6 & 85.8 & 68.0 & 67.3 & 55.2 & 69.2 \\
    \rowcolor{cvprblue!12}
    \textbf{SpaDAG (learned planner)}    & \cmark & \cmark & \cmark & \textbf{70.9} & \textbf{86.0} & \textbf{73.5} & \textbf{70.5} & \textbf{60.5} & \textbf{72.3} \\
    \midrule
    \multicolumn{10}{@{}l}{\textit{Gain from checking}} \\
    \multicolumn{4}{@{}l}{\quad with the base planner} & +4.2 & +1.5 & +7.5 & +4.6 & +6.7 & +4.9 \\
    \multicolumn{4}{@{}l}{\quad with the learned planner} & +1.3 & +0.2 & +5.5 & +3.3 & +5.2 & +3.1 \\
    \multicolumn{10}{@{}l}{\textit{Gain from planner learning}} \\
    \multicolumn{4}{@{}l}{\quad without checking} & +6.8 & +15.6 & +3.0 & +2.9 & +2.6 & +6.2 \\
    \multicolumn{4}{@{}l}{\quad with checking} & +3.9 & +14.4 & +1.0 & +1.6 & +1.1 & +4.4 \\
    \bottomrule
  \end{tabular*}
\end{table*}

\subsection{Plan analysis via no-image answering}
\label{sec:supp_blind}

\begin{figure}[t]\centering
\includegraphics[width=\linewidth]{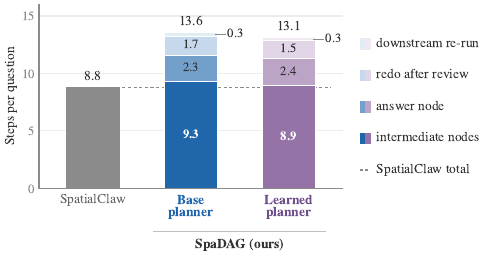}
\caption{\textbf{Breakdown of execution steps per question.} Decomposing the left panel of
\cref{fig:steps_variance} shows that SpaDAG's intermediate nodes use roughly as many steps as SpatialClaw's entire
chain, while the extra steps come from the dedicated answer node and post-review revisions and downstream re-runs.}
\label{fig:supp_steps}
\end{figure}

SpaDAG's planner generates each task graph from the question, and the learned planner is fine-tuned on
planning patterns selected for higher execution scores on held-out questions. To test whether the learned task graphs
inadvertently encode text shortcuts, \cref{tab:supp_blind} evaluates all 5{,}000 questions of \cref{tab:main} without
visual input. Without images, the Qwen3.6-27B~\cite{S-qwen2026qwen3627b} CoT baseline answers from the question
alone, while the two no-image SpaDAG rows feed the question together with each planner's task graph to the same CoT
model.

Without images, reading the question alone scores 36.8 on average, and appending the base or learned task graph leaves
the average essentially unchanged at 36.8 and 37.2. By contrast, providing the images and executing the task graphs
raises SpaDAG's average score by 31.1 and 35.1 points to 67.9 and 72.3, far above the 53.1 of CoT with images. These
results indicate that the learned task graphs do not carry answer shortcuts and that SpaDAG's gains come from executing
them on visual inputs.

\begin{table}[t]
  \centering
  \caption{\textbf{Plan analysis via no-image answering on the 5{,}000 questions of \cref{tab:main}.} Without images,
appending either planner's task graph leaves overall accuracy essentially unchanged from reading the question alone,
scoring 36.8 and 37.2 versus 36.8, which indicates that SpaDAG's gains come from executing the graphs on the images
rather than from text shortcuts.}
  \label{tab:supp_blind}
  \small
  \setlength{\tabcolsep}{0pt}
  \begin{tabular}{@{}p{0.78\columnwidth}>{\centering\arraybackslash}p{0.22\columnwidth}@{}}
    \toprule
    Method & Avg. \\
    \midrule
    \multicolumn{2}{@{}l}{\textit{Without images}} \\
    Qwen3.6-27B~\cite{S-qwen2026qwen3627b} (CoT) & 36.8 \\
    SpaDAG (base planner)     & 36.8 \\
    SpaDAG (learned planner)  & 37.2 \\
    \midrule
    \multicolumn{2}{@{}l}{\textit{With images, from \cref{tab:main}}} \\
    Qwen3.6-27B~\cite{S-qwen2026qwen3627b} (CoT) & 53.1 \\
    SpaDAG (base planner)               & 67.9 \\
    \rowcolor{cvprblue!12}
    SpaDAG (learned planner)            & 72.3 \\
    \bottomrule
  \end{tabular}
\end{table}

\subsection{Execution trajectories}
\label{sec:supp_traj}

Across all 15,000 runs of \cref{tab:main}, three runs on each of the 5,000 questions, we compare the execution
trajectories of the 100-step SpatialClaw~\cite{S-cho2026spatialclaw} baseline and SpaDAG to examine whether planned steps
are enforced, whether answers stay grounded in 3D geometry, and where the extra execution steps are spent. For
trajectory-level labels not directly readable from code logs, Qwen3.8-27B~\cite{S-qwen2026qwen38,S-qwen2026qwen3827b}
annotates 360 runs per system across 120 randomly sampled questions under a fixed rubric,
and SpaDAG's first pass denotes graph execution before the post-run review of \cref{sec:checking}.

\subsubsection{Plan enforcement}
To examine whether generated plans are actually carried out during execution, \cref{tab:supp_plans} audits step
completion, output validity, and failure handling across all 15,000 runs of SpatialClaw and SpaDAG's base-planner first
pass, together with the 360 labeled runs for silent step drops. Although SpatialClaw writes a multi-step text plan with
mandatory checklist items before execution, both remain plain text in context, so at
least 17.8\% of runs never invoke a planned step's tool and 14.7\% of numbered-plan runs drop a step silently without
record. By contrast, SpaDAG's executor drives the graph node by node and checks each returned value against its contract,
delivering valid outputs on 99.1\% of executed nodes while logging and flagging the remaining 0.9\% as unavailable so
malformed values are never passed downstream silently. Representing plans as checkable task graphs thus enforces planned subtasks at runtime and
makes execution failures explicit rather than silent.

\begin{table*}[t]\centering\small
\caption{\textbf{Plan enforcement in SpatialClaw and SpaDAG.} Whereas the 100-step SpatialClaw baseline leaves its text
plan and checklist unmonitored in context, SpaDAG executes its task graph node by node
under output contracts so that planned steps run, return well-formed values, and surface any failure. Statistics cover
all 15,000 runs per system, using SpaDAG's base planner before post-run review, except the share of runs that drop a
step without saying so.}
\label{tab:supp_plans}
\begin{tabular}{@{}>{\raggedright\arraybackslash}p{0.17\linewidth}>{\raggedright\arraybackslash}p{0.385\linewidth}>{\raggedright\arraybackslash}p{0.385\linewidth}@{}}
\toprule
& SpatialClaw (100 steps) with a text plan and checklist & SpaDAG with a task graph \\
\midrule
The plan & A multi-step plain-text plan, where 99.6\% of plans end with a checklist of HIGH-priority items that ``MUST be verified before submitting the final answer''. & A directed acyclic graph of subtasks in which each node declares its inputs and an output contract. \\
\midrule
Is every step run? & \xmark~\emph{Not enforced.} Nothing tracks the steps, and at least 17.8\% of runs skip a planned step. & \cmark~\emph{Enforced.} The executor runs every planned node in 99.99\% of runs, with only 1 of 15,000 runs, or 0.007\%, interrupted by a lost code kernel. \\
\addlinespace
Does every step deliver a valid value? & \xmark~\emph{Not enforced.} The steps declare no output, and nothing in the loop reads the checklist. & \cmark~\emph{Enforced.} Every returned value is checked against the node's contract, and invalid returns are rejected with feedback for retry rather than accepted. 99.1\% of executed nodes deliver a valid value, while the remaining 0.9\% exhaust their step or retry limit and are marked unavailable. \\
\addlinespace
Is a failure noticed? & \xmark~\emph{Not enforced.} 14.7\% of runs drop a planned step without saying so, and nothing records it. & \cmark~\emph{Enforced.} Every failed node is logged and flagged as unavailable to downstream nodes rather than passed along silently, and an answer node without a valid output is prompted once more. \\
\bottomrule
\end{tabular}
\end{table*}

\subsubsection{Grounding answers in 3D geometry}
\begin{figure}[t]\centering
\includegraphics[width=\linewidth]{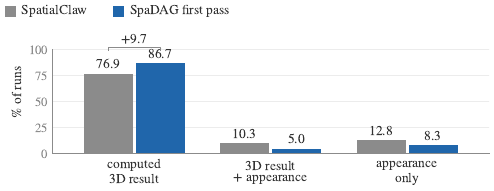}
\caption{\textbf{What each system's answers rest on.} Model labels on 360 runs per system across 120 randomly sampled
questions, 24 per benchmark, using SpaDAG's base planner. SpaDAG grounds its answers in computed
3D results more often than SpatialClaw and relies on appearance alone less often, with the bracket showing the
unrounded difference in percentage points.}
\label{fig:supp_conflict}
\end{figure}

To test whether structured node boundaries keep answers anchored to 3D evidence rather than visual guesswork,
\cref{fig:supp_conflict} compares what each initial answer rests on across the 360 sampled runs per system. SpaDAG
grounds its first-pass answers in computed 3D results in 86.7\% of runs versus 76.9\% for SpatialClaw, a 9.7-point gain
before rounding that holds on every benchmark, and relies on visual appearance alone in only 8.3\% versus 12.8\%. This
shift directly benefits accuracy, since across both systems runs grounded in computed 3D geometry reach roughly 70\%
accuracy compared with about 40\% when relying on appearance alone. Passing structured intermediate outputs into a
dedicated answer node therefore keeps final predictions grounded in 3D measurements instead of falling back to visual
impressions.

\subsubsection{Breakdown of execution steps}
To see where SpaDAG spends its extra steps in \cref{fig:steps_variance}, \cref{fig:supp_steps} decomposes average
execution steps per question by node role and post-review revision across all 15,000 runs. Compared with SpatialClaw's
8.8 steps per question, SpaDAG's intermediate nodes use a comparable 9.3 and 8.9 steps with the base and learned
planners, while the remaining steps go to the dedicated answer node at 2.3 and 2.4 steps, post-review node redos at 1.7
and 1.5 steps, and downstream re-runs at 0.3 steps each. SpaDAG thus performs intermediate perception at nearly the same
step cost as a single-chain agent, with the extra steps coming from explicit answer synthesis and targeted error
revision, while planner learning slightly reduces both intermediate and revision steps.

\subsection{Sources of the remaining errors}
\label{sec:supp_failure}

\providecommand{\failfigdir}{figs/supp_failure}

Across the 5{,}000 questions of \cref{tab:main}, we compare the remaining errors of SpaDAG with the learned planner
against the 100-step SpatialClaw~\cite{S-cho2026spatialclaw} baseline over three runs per question, where multiple-choice
answers are binary and partial-credit MRA scores on numerical questions are binarized at 0.3 or below for failure and
0.7 or above for success. SpaDAG fails on at least two of its three plans on 1{,}046
questions. Of these, 776, or 74\%, are \emph{shared failures} where SpatialClaw also fails on at least two runs, 232,
or 22\%, are \emph{SpaDAG-only failures} where SpatialClaw succeeds on at least two runs, and 38 have intermediate
partial-credit SpatialClaw scores. Under the strictest criterion, all three SpaDAG plans fail while all three
SpatialClaw runs succeed on only 33 questions, against 201 in the reverse direction, showing that most remaining errors
are shared rather than introduced by SpaDAG.

To identify what drives these 776 shared failures, \cref{tab:supp_fail_types} attributes a stratified sample of 56
shared failures, weighted to all 776, using anonymized trajectories labeled independently by
Qwen3.8-27B~\cite{S-qwen2026qwen38,S-qwen2026qwen3827b} and Claude Opus under the same fixed rubric. Both labelers attribute
over 86\% of shared failures to components shared with SpatialClaw, at 86.4\% and 87.6\%, and only 7.3\% and 8.2\% to
SpaDAG's plans, node boundaries, or revisions. The two primary causes are 3D perception tools, at 48.5\% and 32.8\%, and
backbone reasoning, at 21.4\% and 34.5\%, and which dominates depends on the question type. Measurement questions on
distances, depths, sizes, and counts make up 41\% of shared failures, where both agents rely on the same 3D perception
tools and VLM calls, with 3D reconstruction and segmentation inaccuracies dominating distance and
depth errors. Questions on directions, viewpoints, and motion account for 53\%
of shared failures, where SpaDAG already fails far less often than SpatialClaw and the remaining errors on MindCube and
DSI-Bench~\cite{S-zhang2025dsibench} mainly reflect backbone reasoning mistakes
such as misapplied coordinate conventions.

Overall, most remaining errors stem from perception tool inaccuracies and backbone reasoning limits shared with
SpatialClaw, which directly improve with stronger tools and backbones as seen when upgrading to Qwen3.8-27B lifts
SpaDAG from 72.3 to 77.4 in \cref{tab:backbone}. Meanwhile, a small fraction of errors, at 7.3\% and 8.2\% in
\cref{tab:supp_fail_types}, comes from suboptimal task graphs or node-level revisions, leaving further room to improve
plan learning and ground-truth-free checking.

\providecommand{\stk}[2]{\begin{tabular}[c]{@{}c@{}}#1\\[-2pt]#2\end{tabular}}
\begin{table*}[t]
  \centering
  \caption{\textbf{Root-cause attribution of the 776 shared failures between SpaDAG and SpatialClaw.} Evaluated across
three Qwen3.6-27B runs per question from \cref{tab:main}, shares are estimated by two independent LLM labelers on 56
stratified shared-failure cases and weighted to all 776. Both attribute over 86\% of these errors to shared 3D tools and
backbone reasoning rather than SpaDAG's task graphs or revisions.}
  \label{tab:supp_fail_types}
  \small
  \setlength{\tabcolsep}{6pt}
  \begin{tabular}{@{}lccl@{}}
    \toprule
    Root cause & Qwen3.8-27B & Claude Opus & What would reduce it \\
    \midrule
    3D reconstruction or segmentation & 48.5\% & 32.8\% & More accurate 3D tools \\
    VLM call inside the code & 9.4\% & 10.7\% & A stronger backbone \\
    Backbone reasoning & 21.4\% & 34.5\% & A stronger backbone \\
    Visual occlusion or referential ambiguity & 7.1\% & 9.6\% & -- \\
    SpaDAG's plans, node boundaries or revisions & 7.3\% & 8.2\% & Better plans and review \\
    Unclear & 6.3\% & 4.2\% & -- \\
    \midrule
    \emph{Shared with SpatialClaw, the first four causes} & 86.4\% & 87.6\% & \\
    \bottomrule
  \end{tabular}
\end{table*}

\providecommand{\failfigdir}{figs/supp_failure}

\section{Implementation details}
\label{sec:supp_impl}

\subsection{Plan format}
\label{sec:supp_plan}

The planner is called once per question in thinking mode at temperature 0.6 under fixed planning guidelines shared
across all questions and both planners, returning the task graph as a single JSON object as illustrated in
\cref{fig:supp_plan_reply}. Each node defines a unique \texttt{id}, a concise \texttt{task} stating what quantity to
produce rather than how to compute it, named \texttt{inputs} referencing the visual inputs, target objects, or upstream
outputs via \texttt{from}, and an output contract \texttt{produces} specifying the quantity \texttt{type}, coordinate
\texttt{frame} such as world, camera, or image, and \texttt{unit} such as meters, degrees, pixels, or none. A top-level
\texttt{answer\_node} marks the node producing the final answer, and the parser derives the directed DAG edges
automatically from the \texttt{from} references.

Before execution, the returned JSON is checked for schema compliance, unique node and output identifiers, valid
upstream references, acyclicity, and a single answer node. When validation fails, the planner receives one diagnostic
message listing the violated rules and regenerates the JSON object at most once. Across the 5,000 test questions,
98.8\% of initial replies pass immediately and all 100\% pass after at most one repair.

\begin{figure}[t]\centering
\begin{minipage}{\columnwidth}\scriptsize
\begin{verbatim}
{
  "graph_id": "table_heater_observer_move",
  "nodes": [
    {"id": "reconstruct_3d",
     "task": "Produce 3D world-frame centroid
       positions for the table (E1), heater (E2),
       observer chair (E3), and target chair (E4) from
       the input images.",
     "inputs": {"images": {"input": "InputImages"},
       "table": {"entity": "E1"}, "heater": {"entity":
       "E2"}, "observer_chair": {"entity": "E3"},
       "target_chair": {"entity": "E4"}},
     "produces": {"type": "positions_3d", "frame":
       "world", "unit": "m"},
     "outputs": ["h_positions"]},
    {"id": "compute_relationship",
     "task": "Compute the left-right, above-below, and
       farther-closer relationship between the table
       (E1) and heater (E2) as seen from an observer
       positioned at chair E3 and oriented toward
       chair E4, using the 3D world positions.",
     "inputs": {"positions": {"handle": "h_positions",
       "from": "reconstruct_3d"}, "table_entity":
       {"entity": "E1"}, "heater_entity": {"entity":
       "E2"}, "observer_entity": {"entity": "E3"},
       "target_entity": {"entity": "E4"}},
     "produces": {"type": "spatial_relationship",
       "frame": "world", "unit": "none"},
     "outputs": ["h_relationship"]},
    {"id": "answer_node",
     "task": "Select the correct multiple-choice
       option (A, B, C, or D) that matches the
       computed spatial relationship between table and
       heater.",
     "inputs": {"relationship": {"handle":
       "h_relationship", "from":
       "compute_relationship"}},
     "produces": {"type": "Answer", "frame": "none",
       "unit": "none"},
     "outputs": ["h_answer"]}
  ],
  "answer_node": "answer_node"
}
\end{verbatim}
\end{minipage}
\caption{\textbf{Example task graph returned by the planner.} Shown is the JSON output of the base planner on
SPAR-Bench question 2802, with header metadata and its thinking trace omitted and lines wrapped for
display.}\label{fig:supp_plan_reply}
\end{figure}

\subsection{Baseline reproduction and adaptation}
\label{sec:supp_baselines}

\par\noindent\textbf{Common protocol.}
Every row of \cref{tab:main} is evaluated on the same 5,000 questions using a unified scoring script that applies each
benchmark's official metric and subtask weighting as in \cref{sec:exp_setup}, scoring unanswered items as 0. Unless
noted otherwise, images are resized to 768 pixels on the long side and videos are sampled as 32 evenly spaced frames,
matching SpaDAG. All tool-augmented agents run Qwen3.6-27B~\cite{S-qwen2026qwen3627b} served by vLLM~\cite{S-kwon2023vllm}
in thinking mode across every model role while keeping each method's released pipeline, prompts, and tool suite
unchanged except for the adaptations noted below.

\par\noindent\textbf{VLMs without tools.}
General-purpose VLMs use SpatialClaw's~\cite{S-cho2026spatialclaw} chain-of-thought prompt in thinking mode at
temperature 0.6, with InternVL3.5~\cite{S-wang2025internvl35} using its official thinking system prompt, placing final
answers in \verb|\boxed{}| and resampling unfinished replies up to five times. Spatial-specialized VLMs follow each
model's official greedy inference setting, using chain of thought for SpaceR~\cite{S-ouyang2025spacer} and
Spatial-SSRL~\cite{S-liu2026spatialssrl} and direct answering otherwise. Models unsupported by vLLM, namely
VLM-3R~\cite{S-fan2026vlm3r}, VG-LLM~\cite{S-zheng2025vgllm}, Spatial-MLLM~\cite{S-wu2025spatialmllm}, and
SpatialStack~\cite{S-zhang2026spatialstack}, run on their authors' official code and default frame settings.

\par\noindent\textbf{SpatialClaw.}
SpatialClaw~\cite{S-cho2026spatialclaw} runs in its default configuration at temperature 0.6 with the same Depth
Anything~3~\cite{S-lin2026da3} 3D reconstruction and SAM~3~\cite{S-carion2026sam3} segmentation tools used by SpaDAG. Raising
its budget from the default 30 steps, reached on only 3 of the 5,000 questions, to SpaDAG's 100-step budget changes the
single-run average by +0.35, and \cref{tab:main} reports the mean over three independent 100-step runs.

\par\noindent\textbf{GCA.}
GCA~\cite{S-chen2026geometrically} runs with VGGT~\cite{S-wang2025vggt}, MoGe-2~\cite{S-wang2025moge2},
SAM2.1~\cite{S-ravi2025sam2}, Orient-Anything~\cite{S-wang2025orientanything}, and EasyOCR at original image resolution
under its released 25-step limit and answer-format retries. Videos are provided as 32 sampled frames, and Qwen3.6-27B is
registered in GCA's VLM-detector list so open-vocabulary detection uses Qwen3.6-27B rather than falling back to
GroundingDINO~\cite{S-liu2024groundingdino}.

\par\noindent\textbf{MSSR.}
MSSR~\cite{S-guo2026pursuing} runs its two-agent loop with VGGT~\cite{S-wang2025vggt}, GroundingDINO
Swin-T~\cite{S-liu2024groundingdino}, and SAM2.1~\cite{S-ravi2025sam2}, resampling truncated replies.

\par\noindent\textbf{pySpatial.}
pySpatial~\cite{S-luo2026pySpatial} reconstructs scenes offline with VGGT~\cite{S-wang2025vggt} before single-pass program
generation and execution. We extend its multiple-choice answer schema to numeric values and SPAR-Bench movement strings
so non-multiple-choice questions can be scored, and let the model finish its thinking trace before emitting the
structured answer.

\par\noindent\textbf{SpaceTools.}
SpaceTools~\cite{S-chen2026spacetools} runs its released Toolshed tool set with the authors' zero-shot tool-calling loop
for general models.

\par\noindent\textbf{VADAR.}
Because VADAR~\cite{S-marsili2025vadar} takes a single image per question, we evaluate it at original image resolution
with GroundingDINO Swin-T~\cite{S-liu2024groundingdino} and UniDepth V2~\cite{S-piccinelli2026unidepthv2} on all 1,145
single-image questions, 763 in SPBench and 382 in SPAR-Bench, stripping thinking traces before parsing and averaging
over three runs with separately synthesized APIs. {}

\section*{Acknowledgments}
In addition to the LLM usage stated in the main paper, we also used Qwen3.8-27B~\cite{S-qwen2026qwen38,S-qwen2026qwen3827b} and Claude Opus in this supplementary material to analyze execution trajectories and the root causes of failure cases (\cref{sec:supp_traj,sec:supp_failure}).